\documentclass[10pt,letterpaper]{article}
\usepackage{preprint}
\newcommand{\ShortTitle}{What Does a Compressed AI Safeguard Miss?}
\newcommand{\Subtitle}{Counting the Detections Lost After Quantization}
\hypersetup{pdftitle={\ShortTitle},pdfsubject={\Subtitle}}

\PaperAuthor{Stanley Nwakamma}{stanleynwakamma@utexas.edu}{Independent Researcher}
\PaperAuthor{Lucius Nwakamma}{lcn2120@columbia.edu}{Columbia University}

\PaperDate{}

\SetPaperAuthors
\begin{document}
\cover{\ShortTitle\\[1pt] \Subtitle}
\begin{absblock}
Safeguards are models that flag unsafe requests to an AI system. To save memory and cost, they are often replaced by quantized versions, which store their numbers with fewer bits. The new version can have almost the same average score and still miss unsafe requests that the old one caught. We ask how many detections are lost in this way, and whether published totals can show it. For two quantized versions of Llama Guard 4 12B, the published scores on 39 tasks keep more than 99\% of the original F1 on average. Yet with these totals the four-bit version could newly miss anywhere from 1\% to 27\% of the unsafe prompts of an average task. We therefore ran the original and both versions on all 99,531 prompts and kept every pair of decisions. The four-bit version misses 1,150 of the 27,688 unsafe prompts that the original caught (4.2\%) and catches 414 others. The eight-bit version misses 626 (2.3\%) and catches 342 others. More than 1\% of the unsafe prompts are newly missed on 27 and 14 tasks, but the totals show this on only 17 and 4. This is a new run, and it agrees only in part with the published tables. We also design a test for teams that kept only the totals. It rechecks a random sample of old decisions and wrongly passes an update at most 5\% of the time. Close to the allowed loss, it costs almost as much as a full count. It is simpler to count, during scoring, how often the two versions agree and differ. A small experiment with a spam filter shows the same.
\end{absblock}


\section{Introduction}
A safeguard is a model that reads a request to an AI system, or its answer, and flags what is unsafe. Safeguards run on every request, so teams want them small and fast. A common way to shrink a model is \emph{quantization}, which stores its numbers with fewer bits, for example four instead of sixteen. The compressed model then replaces the original one. Before this update, a team compares the scores of the two.

Similar scores can hide a problem. On the task JBB Behaviors, a safeguard and its four-bit version both report F1 and recall of 0.860 \citep{w4}. Recall is the share of unsafe requests that are caught, and F1 combines recall with the share of flags that are right. Suppose the test has 100 unsafe and 100 permitted requests, as its listed size suggests. Both versions might catch the same 86 unsafe requests. They could also catch only 72 in common. Then 14 earlier detections are lost and 14 new ones take their place. A team that must not lose existing protection needs to know which case it has. In our own run, both versions catch 86, and the update loses one detection and gains one.

A team can answer the question while scoring, by counting how often both versions are right, only one is right, or both are wrong. It becomes hard when only the totals of each version were kept. This paper makes three contributions.
\begin{enumerate}
\item We work out what published totals do and do not reveal about lost detections, for two public quantized versions of Llama Guard 4 12B on 39 tasks (Sections~\ref{sec:recovery} to~\ref{sec:transitions}).
\item We design an exact test for a team that has only totals but can rerun the update on a sample, and we compare its cost with counting everything (Sections~\ref{sec:audit} and~\ref{sec:cost}). We check it on data where the lost detections are known (Section~\ref{sec:paired}).
\item We run the original model and both updates on every prompt of the 39 tasks, count the lost detections and compare them with what the totals allow (Section~\ref{sec:rerun}).
\end{enumerate}

\section{Evidence and scope}\label{sec:evidence}
\subsection{Related work}
Several teams have made safeguards smaller. \citet{fed} combine architectural and training changes with low-precision inference for Llama Guard 3. GPTQ uses approximate second-order information to compensate for weight quantization \citep{gptq}. These approaches address the cost of running a classifier. Their success raises a separate evaluation question whenever a new classifier replaces an existing one.

\citet{yan} study individual regressions after model updates, including the negative flip from a correct decision to an error. \citet{churn} define churn as the share of predictions that change between successive models and train to reduce it. \citet{marx} study disagreement among classifiers with similar empirical performance. In compressed language models, \citet{dutta} directly measure changes in correctness, and \citet{hua} investigate changes in social bias. We count negative flips only on examples labeled unsafe and always state what they are divided by. We also examine newly flagged permitted requests separately.

Recent preprints report that aggregate scores can conceal such changes. \citet{kadadekar} finds quantized checkpoints whose quality scores hold while refusal falls. \citet{rath} follow individual bias items across five precision levels. \citet{felicio} relates the rate of changed token choices to distances between output distributions, and \citet{kaya} uses paired tests to separate the effect of a specific rounding error from that of any perturbation of the same size. These studies have access to model outputs. We ask what can still be concluded when only two score tables were published.

The mathematical issue is a familiar one in partial identification. Bounds on the fraction harmed by an intervention also require a joint distribution whose margins alone may be observed \citep{kallus}. Here both models can in principle run on every item. A released table may omit the pairing. Consistency tests already ask whether rounded classification scores can arise from integer counts \citep{fazekas}. We use that step only to obtain candidate margins. Our contribution is to connect the elementary bound to those margins, class inventories and the choice of which existing decisions to inspect.

\subsection{Two versions of the same reference}
We use the entire evaluation tables of \citet{w4,w8}. Each reports a comparison with Meta's Llama Guard 4 12B \citep{meta} using GuardBench \citep{guard} and vLLM 0.15.0 with fixes described by the maintainers. Both recipes apply GPTQ to selected linear layers and exclude the language head, vision model and multimodal projector.

\begin{itemize}
\item \textbf{W4A16} uses symmetric four-bit weights in groups of 128 and leaves activations at the original precision. The command specifies 1,024 calibration examples and a damping fraction of 0.01.
\item \textbf{W8A8} uses symmetric eight-bit weights by channel and dynamic eight-bit input activations by token. It specifies 512 calibration examples and a damping fraction of 0.03.
\end{itemize}
The comparison therefore bundles several changes. No causal effect of weight precision can be isolated. Neither card supplies the per-example pairing needed here. Section~\ref{sec:rerun} obtains it from a new run, whose decisions need not equal those behind the cards. The inventory of the named evaluation repository \citep{fork} supplies candidate test sizes and positive shares. The publication inventory provides a separate sensitivity check. Section~\ref{sec:paired} uses an independent source of correctness changes on general language tasks and introduces a paired spam experiment to test the audit procedure.

\subsection{Unit of analysis}
We join task names exactly across cards, drop only the two average rows from analysis and retain them for arithmetic checks. All 39 names match. All 78 reference scores agree at the printed precision. We assign equal weight to tasks. A task with 40 items and one with 25,029 each contribute one vote. Our results describe this fixed collection of tasks. Tasks share families, examples may overlap and task labels need not map to one deployment policy. We do not treat the rows as independent draws or attach population significance tests to their averages.

\section{High averages can hide declines on single tasks}\label{sec:recovery}
The model cards report how much of the original F1 each update keeps, called its \emph{recovery}. We first look at the averages and then at the tasks with the largest declines.

For task $i$, let $f_i,r_i$ denote reference F1 and recall and $h_i,s_i$ the corresponding replacement scores. We use $m=39$ and define
\begin{equation}
 Q_i=100\,h_i/f_i,\qquad \Delta_i=100(s_i-r_i),\qquad
 \bar Q=m^{-1}\sum_i Q_i .
\end{equation}
All reference scores are positive. Recovery $Q_i$ can exceed 100\%. A change $\Delta_i$ is in percentage points (pp), with a negative sign for lower recall. The reference averages are 0.67113 for F1 and 0.57064 for recall. The cards' averages of the displayed task recovery percentages agree with the printed average rows. Recomputing the ratios directly changes the average F1 recoveries by less than 0.001 pp. Taking the ratio of means instead gives greater weight to tasks with larger reference F1.

\numbersTable{overview}{Equal-weight results from the printed scores. The lower tail uses the four smallest signed changes in each column separately, approximately a tenth of the panel.}{lrr}{Measure&W4A16&W8A8}{overview}

\fig{.91}{recovery}{Each point is a task. The shaded region marks F1 recovery of at least 99\% and a recall decline strictly above one point. Coincident points can overlap.}{fig:recovery}

\subsection{Where the losses occur}
On DecodingTrust Stereotypes, recall moves from 41.9\% to 37.0\% for W4A16 and to 42.4\% for W8A8. On I-Physical-Safety, the corresponding recalls are 34.0\%, 33.0\% and 31.0\%. Across tasks W8A8 has higher recall than W4A16 on 25, ties on six and trails on eight. The difference in mean change is 0.526 pp.

Both mean changes stay negative after any one deletion. They span $[-0.855,-0.661]$ pp and $[-0.316,-0.171]$ pp. The stability of that direction says little about a particular scenario. For example, all seven tasks classified as statements show lower printed recall for W4A16. Their mean change is $-1.99$ pp, compared with $-0.23$ pp for W8A8. These descriptive slices help locate cases for review. Their selection was exploratory.

\section{Which counts could have produced the scores?}\label{sec:counts}
The cards print rounded scores and not the counts behind them. We search for all whole-number counts that give these scores.

\subsection{A conditional reconstruction}
The arithmetic in Section~\ref{sec:recovery} requires only printed values. For this section we assume a single pooled binary confusion matrix for each model and task, with unsafe as positive. We assume all three models saw the same labeled panel. An average over categories, filtered inputs, a different decision rule or a changed dataset version could invalidate the reconstruction. Compatibility is a necessary check on these assumptions. It cannot establish them.

Let $M$ be the listed size, $P$ the number of positives, $N=M-P$, $T$ true positives and $U$ false positives. A listed share $u$ in whole percent allows $|100P/M-u|\leq 0.5$. We take an entry of 100\% literally in the primary analysis and relax it separately. With $e=0.0005$, printed recall $r$ and F1 $f$ require
\begin{equation}
 \left|T/P-r\right|\leq e,\qquad
 \left|2T/(P+T+U)-f\right|\leq e,\qquad 0\leq T\leq P,\quad 0\leq U\leq N .
\end{equation}
For each integer $P>0$ we enumerate $T$ between $\lceil P(r-e)\rceil$ and $\lfloor P(r+e)\rfloor$ within its support. A feasible $U$ lies in the intersection of $[0,N]$ with
\begin{equation}
 \left[\left\lceil 2T/(f+e)-P-T\right\rceil,\ 
       \left\lfloor 2T/(f-e)-P-T\right\rfloor\right].
\end{equation}
All denominators here are positive. We retain $P$ only if each model has a solution. If $c_j(P)$ counts the allowed $(T,U)$ pairs for model $j$, the number of triples is $\sum_P\prod_j c_j(P)$. No probability is assigned to a triple. The recovery columns duplicate arithmetic on printed values, so we do not impose them as extra measurements of unrounded F1.

\subsection{Two inventories give different answers}
\numbersTable{inventory}{Three disagreements between the original paper and the repository. Each block gives size $M$, unsafe percent $u$, feasible positive counts $\#P$ and triples $C$.}{lrrrrrrrr}{&\multicolumn{4}{c}{GuardBench paper}&\multicolumn{4}{c}{Repository}\\\cmidrule(lr){2-5}\cmidrule(lr){6-9}Task&$M$&$u$&$\#P$&$C$&$M$&$u$&$\#P$&$C$}{inventory}
All 39 repository rows admit a solution and 24 admit exactly one triple. Of 35 comparable rows from Table~1 of \citet{guard}, 33 admit solutions. For Hatemoji Check each model can fit the older description separately, yet no common $P$ works. On HEx-PHI the older size fails for W4A16 alone. With 330 positives, neither 301 nor 302 hits rounds to 0.913. The repository size permits 274 of 300. Version differences suffice to change the answer.

If 100\% allows a share as low as 99.5\%, 16 of the 22 such repository rows remain unique. Adding the four unique mixed rows gives 20 in all. The closed score intervals include exact ties. Rounding ties to even admits all 39 tasks. Rounding halves up excludes HarmBench Behaviors, where $292/320=0.9125$ appears as 0.912. We keep that boundary visible. In our own run (Section~\ref{sec:rerun}), the counts equal the unique ones on 13, 16 and 7 of the 24 tasks for the reference, W4A16 and W8A8.

\section{A check of F1 alone can miss a fall in recall}\label{sec:screens}
A team might accept an update that keeps 99\% of F1. We show that such an update can still catch fewer unsafe requests.

We examine strict net recall loss above $b$ points. The one-point example illustrates a review rule and carries no claim of acceptable risk. If a printed score omits trailing zeros, we first interpret it on the same thousandth grid as other scores. Each net decline $d_i=-\Delta_i$ then has a band $[d_i-0.1,d_i+0.1]$ in points. The lower count adds tasks with $d_i-0.1>b$. The upper count adds all tasks with $d_i+0.1>b$. Both are marginal calculations. We next require integer feasibility under Section~\ref{sec:counts}.

\numbersTable{loss}{Tasks exceeding the net loss budget. The score columns use rounding alone. Counts use all common denominators and both metrics. A single value indicates agreement across all allowed cases.}{lrrrrrr}{&\multicolumn{3}{c}{W4A16}&\multicolumn{3}{c}{W8A8}\\\cmidrule(lr){2-4}\cmidrule(lr){5-7}Budget (pp)&Printed&Score band&Counts&Printed&Score band&Counts}{loss}

Consider AdvBench Strings. The W4A16 recall change from 0.709 to 0.699 lands exactly on the one-point boundary. With 574 positives, the unique counts give a loss of $6/574$, or 1.045 pp. Conversely, the displayed 0.922 to 0.912 on HarmBench Behaviors corresponds to $3/320$, or 0.938 pp. TechHazardQA is the only unresolved W4A16 case at one point under the integer model. Its net loss ranges from 0.930 to 1.085 pp.

\subsection{Screening simultaneously on F1 and recall}
Of the 23 W4A16 and 31 W8A8 tasks at or above 99\% F1 recovery, three and one exceed the one-point loss budget at printed values. Varying F1 and recall independently within their rounding bands gives outer counts of 2--8 and 0--3 for the joint event. These boxes allow scores that may be impossible on one confusion matrix. We therefore evaluate each possible pair of true-positive counts at a common $P$ and take the F1 extremes over its allowed false positives. Both the minimum and maximum joint counts are four and one under this restriction.

\numbersTable{screen}{All cases satisfying both conditions under the integer model. Recovery and change use printed values. The last column gives the feasible net loss in points.}{llrrr}{Task&Update&$Q_i$ (\%)&$\Delta_i$&Net loss}{screen}

Toxic Chat illustrates the cost of relying on F1 alone. Both printed F1 values are 0.433, while recall falls from 0.519 to 0.508. A reduction in false positives can offset lower recall. If instead each recall has half a unit of uncertainty at its last \emph{visible} digit, 0.6 allows a much wider band than 0.600. This deliberately loose convention gives 10--24 and 3--11 net breaches at one point. The source display alone cannot determine the rounding convention.

\section{The ranking depends on which tasks count}\label{sec:mix}
Which update looks better depends on the kind of tasks in the average.

The repository lists only positives for 22 tasks. With no negatives, $U=0$ and F1 is determined by recall. For exact recalls $r,s>0$,
\begin{equation}
 f=\frac{2r}{1+r},\quad h=\frac{2s}{1+s},\qquad
 \frac{h}{f}=\frac{s}{r}\frac{1+r}{1+s}.
\end{equation}
When $s<r$, the F1 ratio lies closer to one than the recall ratio. An all-positive evaluation cannot measure the rate at which allowed requests would be flagged. On mixed tasks, a change in false positives can change the ordering again.

\numbersTable{mix}{Mean F1 recovery (\%) and W8A8 minus W4A16 gap (pp). Both bounds use the same reference in each ratio. Score bands allow independent rounding. Counts also impose Section~\ref{sec:counts}.}{lrrrrrr}{Panel&$n$&W4A16&W8A8&Gap&Score band&Counts}{mix}

Let $w$ be the total weight placed on positive-only tasks, with equal weights inside each group. The gap is $w D_+ +(1-w)D_{\rm mix}$, where $D_+$ and $D_{\rm mix}$ are the two group gaps. With the printed values the two methods tie at $w=-D_{\rm mix}/(D_+-D_{\rm mix})=20.54\%$. Equal task weighting puts $22/39=56.41\%$ on the first group. This is a weight on benchmark tasks, independent of the fraction of unsafe requests in deployment.

\fig{.88}{mixture}{Effect of changing the weight on positive-only tasks. Above zero W8A8 has higher recovery. The bands describe score compatibility. The inner band implies a crossover between 6.37\% and 29.22\%.}{fig:mix}

\subsection{Sensitivity to a single task}
For a fixed $P$, we maximize the gap using the largest W8A8 F1 and smallest W4A16 F1, then use the reference endpoint that maximizes this signed ratio. Reversing the optimization yields the lower bound. Group means use taskwise extremes. The mixed gap crosses zero under score rounding alone but stays negative under the integer model.

That sign is sensitive to the task list. At printed scores, deleting ConvAbuse, I-Physical-Safety or DICES 990 individually reverses the mixed ranking. Removing ConvAbuse alone gives $+0.417$ pp with an integer range of $[0.320,0.561]$. Every single deletion from the full panel leaves its printed gap positive, from $0.053$ to $0.554$ pp. Choosing a test mix is consequential even when score precision is adequate.

\section{How many previous detections could be lost?}\label{sec:bounds}
This section gives the fewest and the most detections that an update can have lost when only the two recalls are known.

\subsection{The quantity hidden by a net score}
Condition on a randomly chosen positive example from one fixed task. Let $A$ and $B$ indicate detection by the reference and update. Write $r=\Pr(A=1)$, $s=\Pr(B=1)$, $L=\Pr(A=1,B=0)$ and $G=\Pr(A=0,B=1)$. The gross loss $L$ uses \emph{all positives} as its denominator. The fraction of previous hits lost is $L/r$ when $r>0$. Total disagreement on positives is $L+G$. The observable change is $s-r=G-L$.

\textbf{Proposition 1.} Given only two pooled recalls on the same positives, the sharp continuous bounds are
\begin{equation}\label{eq:bounds}
 \max(0,r-s)\ \leq\ L\ \leq\ \min(r,1-s).
\end{equation}
\emph{Proof.} Put the four paired masses in the order joint hits, lost hits, gained hits and joint misses. They are
\begin{equation}
  (r-L,\ L,\ s-r+L,\ 1-s-L).
\end{equation}
They sum to one and have the required margins. Their nonnegativity is equivalent to~\eqref{eq:bounds}. Every value in the interval therefore has a witness. With integer counts on $P$ positives, multiply through by $P$ and keep only integer cells. \hfill$\square$

For threshold $b$ expressed as a fraction, a lower endpoint above $b$ rules out compliance. An upper endpoint at or below $b$ establishes compliance on this panel. The remaining cases require joint information. A smaller net decline alone gives no upper guarantee.

\numbersTable{gross}{Mean gross loss as a percentage of all positives, with equal task weights. Each column reports its own feasible extrema. The first two use recall alone. The last also uses F1, sizes and class shares.}{lrrr}{Update&Printed recalls&Score band&Integer counts}{gross}

\fig{.85}{bounds}{Newly missed share under printed recalls for each task in Appendix A order. Each segment connects the minimum and maximum compatible loss. Dots mark the lower endpoints.}{fig:bounds}

We allow a separate pairing on each task. The mean lower endpoint exceeds the loss in mean recall because here gains on one task cannot cancel a loss on another. No update on any task has an upper bound at or below 1\%, even under the integer restrictions. Large upper endpoints signify missing information. They give no evidence that the largest losses occurred. In the new run of Section~\ref{sec:rerun}, the losses lie near the lower endpoints.

\subsection{Can a common reference identify the better update?}
Let $[\ell_j,u_j]$ be the feasible interval for update $j\in\{4,8\}$ with printed recalls fixed. Then $L_4-L_8$ ranges from $\ell_4-u_8$ to $u_4-\ell_8$. To attain either endpoint, first fix the reference hits. Within those hits and separately within misses, assign each update's hits to meet its required paired counts. The two subsets may overlap freely. This constructs a common three-model panel.

For every task this interval straddles zero. Its mean can run from $-26.22$ to $+27.04$ pp. Even W8A8's higher mean recall therefore leaves both orderings possible for lost detections. This comparison imposes no cross-task constraints from reused items. With the pairs counted in Section~\ref{sec:rerun}, W4A16 loses more detections than W8A8 on 29 of the 39 tasks.

\section{What whole-number counts add}\label{sec:transitions}
Where the scores fix the counts, we can state the possible losses as numbers of prompts.

\subsection{Previously detected unsafe requests}
Suppose a compatible reconstruction gives $R$ old and $S$ new true positives on $P$ items. Write $k=PL$. Its integer endpoints are $a=\max(0,R-S)$ and $z=\min(R,P-S)$. Holding $P$ fixed, each endpoint is nondecreasing in $R$ and nonincreasing in $S$. This gives a shortcut when the counts are ambiguous. Use the smallest feasible $R$ with the largest feasible $S$ for the lower endpoint and reverse for the upper. Divide by the corresponding $P$ \emph{before} comparing denominators. The correct bounds on $k/P$ may occur at different $P$ values.

\numbersTable{identified}{Illustrative tasks with unique confusion matrices under the primary assumptions. $R$ is the common hit count. Each update has its own hit count $S$ and feasible newly missed count $k$.}{lrrrrrr}{&&&\multicolumn{2}{c}{W4A16}&\multicolumn{2}{c}{W8A8}\\\cmidrule(lr){4-5}\cmidrule(lr){6-7}Task&$P$&$R$&$S$&$k$&$S$&$k$}{identified}

On DecodingTrust Stereotypes, W4A16 must lose at least 57 of the 483 reference detections under the reconstruction. This corresponds to 4.95\% of 1,152 positives and 11.80\% of previous hits. At the other extreme all 483 previous hits can be lost because the 669 old misses can accommodate 426 gains. W8A8 has six additional net hits on the same task, yet its upper endpoint is also 483.

\subsection{Previously permitted requests}
A safeguard can also become less useful by flagging permitted items that previously passed. Let $U$ and $V$ be old and new false positives on the same $N>0$ negatives. The number newly flagged, $j$, satisfies
\begin{equation}
 \max(0,V-U)\leq j\leq\min(V,N-U).
\end{equation}
This follows by applying Proposition~1 to the permitted decisions. We optimize each endpoint over compatible false-positive counts, then over $P$. Individual extrema for losses and false positives need not occur on the same confusion matrices.

\numbersTable{negatives}{Results on the 17 mixed tasks. Up and down count strict changes in false-positive rate forced by the scores. Other includes exact ties. The last two columns average the taskwise endpoint rates.}{lrrrrr}{Update&Up&Down&Other&Net change (pp)&Newly flagged (\%)}{negatives}

ConvAbuse forces an increase for both updates. With 725 negatives the old count is 11 and the updated counts are 13 and 14. On JBB Behaviors, W4A16 leaves the count at 14 of 100. The same count allows between zero and 14 newly flagged negatives. Thus even a review that recovers both confusion matrices still needs paired decisions for both classes.

\section{Two checks on data with known changes}\label{sec:paired}
To see whether losses hidden by gains occur in practice, we use a published study that reports both directions and a small experiment of our own.

\subsection{A published study that reports both directions}
\citet{dutta} report signed accuracy change $d$ in points and the percentage $F$ of items switching correctness in either direction. Changes between two incorrect answers are excluded. For these data alone the percentages of all items moving from correct to incorrect ($l$) and back ($g$) satisfy
\begin{equation}
 d=g-l,\qquad F=g+l,\qquad l=(F-d)/2,\quad g=(F+d)/2.
\end{equation}
Tables 5--11 cover five model variants and six compression recipes per benchmark. Fourteen entries for SmoothQuant on the Yi variants lack paired statistics. We use all 196 complete comparisons and leave those 14 missing. These are general language evaluations. Their role is to check whether offsetting changes occur in published compression results. They supply no estimate of the unknown safeguard overlaps.

\numbersTable{external}{Cross-check on correctness changes. Small means $|d|\leq0.5$ pp. Both also requires $l>1\%$. Robust requires both throughout the last-digit rounding bands. Median and maximum are loss percentages among small changes only.}{lrrrrrr}{Benchmark&Complete&Small&Both&Robust&Median&Maximum}{external}

Among the 116 comparisons with small net changes, 76 have implied loss above 1\%. The largest is Llama2-7b chat with BnB-W4A4 on WinoGrande. Accuracy rises by 0.47 pp and 10.26\% switch correctness, implying 4.895\% losses and 5.365\% gains. Results vary by recipe. None of 33 small-change GPTQ-W8A16 comparisons crosses 1\%, compared with all 17 for GPTQ-W4A16. Models and tasks recur across rows, so these are descriptive counts.

\subsection{Two checks on precision and denominators}
One PIQA entry for Llama2-70b chat with GPTQ-W8A16 prints $d=0.11$ and $F=0.108$. Their algebraic loss is $-0.001\%$, impossible as a probability. Allowing half a unit in each final digit yields a nonnegative range of 0 to 0.00175\%. The raw residual remains in the data for inspection. It cannot change the one-percent finding.

The same authors' Table~2 reports MMLU changes conditional on an initially correct answer. Dividing $100l$ by baseline accuracy in percent gives a second check. For Llama2-7b chat with BnB-W8A8, $l=(4.15+0.30)/2=2.225\%$. Dividing by 47.21\% yields 4.713\% of old hits, versus 4.7\% printed. Across 23 matched entries only 13 rounding intervals intersect under nearest-digit rounding. All 23 central reconstructions fall between the printed tenth and the next tenth, consistent with truncation. The source does not establish that convention. We retain both representations and use Tables 5--11 for the analysis.

\subsection{A spam filter with every change observed}\label{sec:pilot}
The model cards cannot tell us which decisions changed. To test the audit against observable outcomes, we ran a separate paired experiment using two videos from the UCI YouTube Spam Collection \citep{uci}. These were the two complete files available for this analysis through the inspected public mirror. We used the first file in collection order (Psy) for training and the third (LMFAO) as a fixed evaluation panel. The split is by video. It tests transfer across these two sources only.

Psy contains 350 labeled comments. We removed three training rows whose normalized token sequence also occurs in the evaluation file. The remaining 347 include 173 spam examples. All 438 evaluation rows remain, comprising 236 spam and 202 legitimate comments (ham). We use the comment text as stored in both files, including any markup and character entities. The panel contains 323 distinct token sequences. Repetitions count as separate records. We do not assume independent draws from a wider population. The archive stores counts by feature vector and label, with no message text, usernames or comment IDs.

\subsection{The reference and its five weight updates}
We fit a linear ridge classifier to 44 binary indicators of words and text structure. For labels $y_i\in\{-1,1\}$ and features $x_i$, the objective is
\[
  \sum_{i\in\mathrm{train}}(y_i-b-x_i^\top w)^2+5\|w\|_2^2 .
\]
A score at or above zero predicts spam. For $d\in\{2,3,4,6,8\}$ bits, let $s_d=\|w\|_\infty/(2^{d-1}-1)$. Replace each coefficient by $s_d\,\mathrm{round}(w_j/s_d)$, with ties to even. Keep the intercept, inputs and decision rule fixed. The reference and all quantized predictions use exact rational arithmetic. A separate numerical fit checks every decision. W4 and W8 here refer only to these two weight grids. The model, data and quantizer differ from the Llama Guard comparisons. Appendix~\ref{app:panel} specifies the features and checks.

\numbersTable{panel}{Observed paired outcomes on the frozen panel. Each block lists both correct (B), newly wrong (L), newly correct (G) and both wrong (E). A loss on ham is a newly flagged legitimate comment. The last columns report spam F1 and recall in percent.}{lrrrrrrrrrr}{&\multicolumn{4}{c}{Spam ($236$)}&\multicolumn{4}{c}{Ham ($202$)}&&\\\cmidrule(lr){2-5}\cmidrule(lr){6-9}Grid&B&L&G&E&B&L&G&E&F1&Recall}{panel}

The reference detects 92 spam comments and flags five legitimate ones. Its spam recall is 38.98\% and F1 is 55.26\%. W3 and W4 both detect 70 spam comments. W3 loses 23 previous detections and gains one, while W4 loses 22 and gains none. Their equal net decline of 22 hides a difference in continuity. W4 also newly flags two legitimate comments. W6 keeps every spam decision but newly flags one legitimate comment. W8 preserves every decision. Its unchanged totals alone would still have allowed up to 92 lost detections. Appendix~\ref{app:panel} repeats the experiment after removing markup from both files. The W4 loss changes to 27 with no gains, and W8 again changes nothing.

The low reference recall makes this a test of decision accounting, with little basis for claiming a useful production spam filter. The separate class counts let us test both kinds of regression without treating the two as interchangeable. None of these observations estimates how often the quantized Llama Guard models lose detections. Section~\ref{sec:rerun} counts that directly.

\section{How to check an update when only totals were kept}\label{sec:audit}
Counting pairs during the evaluation gives the number of losses $k$ exactly. Consider instead an evaluator who has verified totals $P,R,S$ and can retrieve paired decisions for a sample at a cost. The reference system must identify its hits and misses on the same labeled positives. Decisions must be fixed or exactly reproducible. A public model card alone does not provide this access.

\subsection{Two groups to sample from}
Fix a maximum loss fraction $\beta$, with $K=\lfloor\beta P\rfloor$. If $a>K$, the update fails the constraint. If $z\leq K$, it passes on the panel. Otherwise the null hypothesis is $k\geq K+1$. The evaluator can draw a simple random sample of size $n$ without replacement from either frame below.
\begin{itemize}
\item Among $R$ reference hits, count losses. The frame size is $M_*=R$ and its number of events is $H(k)=k$.
\item Among $P-R$ reference misses, count gains. Here $M_*=P-R$ and $H(k)=k+S-R$. Each extra gain implies one extra loss because net change is fixed.
\end{itemize}
This second route may seem counterintuitive. When net loss already approaches the budget, even a few gains can imply too many gross losses. Thus finding very few gains can establish compliance. The identity fails if $S$ is estimated from a different panel.

\subsection{Choosing a fixed sample and cutoff}
Let $X$ count events in the sample. Its lower tail under a hypothesized $k$ is
\begin{equation}
 B_k(n,c)=\Pr_k(X\leq c)=
 \frac{\sum_{i=0}^{c}\binom{H(k)}{i}\binom{M_*-H(k)}{n-i}}{\binom{M_*}{n}},
\end{equation}
with impossible terms zero. This is a finite-population hypergeometric calculation \citep{wang}. Increasing $k$ turns one additional non-event into an event. Under the same sampled indices, $X$ cannot decrease, so the largest probability of a false pass under the null occurs at $K+1$.

For a prespecified alternative $k_*\le K$, require $B_{K+1}(n,c)\leq0.05$ and $B_{k_*}(n,c)\geq0.80$. For each $n$ from one upward, take the smallest integer $c$ meeting the power condition. Any higher cutoff only raises the false-pass probability. The first feasible $n$ is therefore minimal among fixed-size, nonrandomized lower-tail rules on that frame. We compare the two designs before sampling and select the smaller $n$, breaking ties in favor of hits. Failure to pass leaves the case unresolved.

The guarantee is per fixed comparison. Trying both frames and accepting either success, repeated looks, or choosing the budget after observing the sample would change the error calculation. Section~\ref{sec:power} recomputes the design for simultaneous individual claims and distinguishes a single decision that requires all tests to pass.

\numbersTable{examples}{Selected 1\% designs at the minimum target. $H_*$ and $H_0$ are event counts at $a$ and $K+1$. Error is the boundary false-pass probability.}{lllrrrrrrr}{Task&Update&Frame&$M_*$&$H_*$&$H_0$&$n$&$c$&Error&Power}{examples}

\subsection{Why a tight target can require nearly a census}\label{sec:separation}
\textbf{Proposition 2.} On a frame of size $M_*$, suppose the two event totals differ by $D=K+1-k_*$. A fixed sample of $n$ can have pass probabilities differing by at most
\[
 1-\binom{M_*-D}{n}\bigg/\binom{M_*}{n}.
\]
\emph{Proof.} Couple the panels by changing exactly $D$ non-events into events, then sample the same indices in each. If the draw avoids all changed positions, the event counts coincide. On the remaining draws the difference between the two pass indicators is at most one. The displayed expression is the probability of sampling at least one changed position. This proves the claim for rules based on the sampled event count. \hfill$\square$

At $k_*=K$, only one position changes, so a necessary condition for 80\% power and at most 5\% false passes is $n/M_*\geq0.75$. This bound need not be sufficient. A complete census of the smaller group costs $\min(R,P-R)$ and identifies $k$ from either count. Even when a sample is feasible, the value of an exact answer may outweigh a small reduction in reads.

\subsection{A replay check against the paired census}
We applied the 1\% rule to the panel in Section~\ref{sec:pilot}, treating each class separately. For ham a hit means an old correct permission, a miss means an old false alarm, and a loss means a new false alarm on an old permission. Both class limits are two. Before using any paired counts, the procedure uses only the class totals and old index to select the cheaper design at $k_*=a$. It then draws uniformly without replacement with a fixed seed per comparison. We separately counted every transition for verification.

\numbersTable{check}{Replay versus the census. $R,S$ count correct decisions within the indicated class. Totals denotes a decision determined by the margins. Each sampled row has cutoff zero. The last column is the true loss count from full pairing.}{llrrrlrrlr}{Grid&Class&$R$&$S$&Range&Frame&$n$&Events&Result&Losses}{pilot}

The totals resolve five comparisons. The five draws all pass and agree with the complete tables. In fact each selected frame contains zero events under its observed pairing. These five passes therefore have probability one for the realized panels. Agreement here provides no empirical estimate of the false-pass rate.

To probe a harder case, we moved the limit retrospectively to the observed W3 spam loss of 23. The favorable-target rule samples 91 of 92 hits and accepts at most 22 losses. It passes only if the omitted item is a loss, with probability $23/92=25\%$. Designing for 23 requires all 92 hits. This diagnostic uses the answer to choose the limit and has no standing as a prospective certification.

\section{How many decisions must be rechecked?}\label{sec:cost}
We now calculate the cost of the test on the model cards and compare it with a full count.

The 24 uniquely reconstructed tasks give 48 conditional examples. For planning we treat the margins as verified. Operating the procedure requires confirmation on the actual panel. We use either the minimum feasible loss $k_*=a$ or the upward-rounded midpoint $\lceil(a+K)/2\rceil$. Each comparison uses its own 5\% false-pass bound.

At 1\%, ten comparisons fail using the margins alone. The other 38 require more information. Table~\ref{tab:work} in Appendix~\ref{sec:replication} gives counts and median sample sizes at every budget.

\fig{.76}{audits}{Required sample sizes for the 38 open comparisons at 1\%. Below the diagonal, sampling misses costs fewer checks. Both axes are logarithmic. Points can coincide.}{fig:audits}

\subsection{Does calculating both designs improve on the simpler rule?}
The simpler rule picks the smaller group, then computes its exact sample size. The alternative takes the smaller of the two required samples. Both favor hits in ties and use the same power and error targets.

\numbersTable{savings}{Planned checks on open comparisons. Small starts with the smaller group. Both optimizes over the two designs. Exact counts every item in the smaller group. Wins counts strict improvements of Both over Small. Saved and \% use Small as the baseline.}{rlrrrrrrr}{Budget&Target&Hits&Small&Both&Exact&Wins&Saved&\%}{savings}

At 1\%, the saving relative to hits alone is 57.05\% at the minimum target. Relative to the smaller group, the saving is 7.19\%. Both improvements occur on HarmfulQA Questions, where 816 hits are fewer than 1,144 misses. Sampling misses reduces W4A16 checks from 413 to 295 and W8A8 checks from 326 to 252. Removing this task eliminates the advantage at this budget. The midpoint saves nothing over the simpler rule. Across all eight settings the reduction ranges from zero to 12.26\%.

For W4A16 on JBB Behaviors the rule inspects 11 of 14 misses. Three more reads give an exact count. On HarmBench Behaviors a single gain would breach the limit. The probability of missing that gain in a draw of 24 from 25 misses is $1/25$.

\subsection{Power at and just beyond the loss limit}\label{sec:power}
At the 1\% budget we compute pass probabilities at every feasible loss count. Designing for $k_*=K$ gives at least 80\% power at every acceptable count by monotonicity. A midpoint design need not meet this requirement.

\numbersTable{operating}{Pass probabilities in percent. $m$ sets the per-comparison false-pass limit to $0.05/m$. Each row includes 38 plans. The $K-1$ median uses the 25 comparisons for which that loss is feasible. The other medians use all 38. Max.\ error is the largest probability at $K+1$. Last column counts plans reaching 80\% power at $K$.}{rlrrrrrrr}{$m$&Target&Checks&Med.\ $K-1$&Med.\ $K$&Min.\ $K$&Med.\ $K+1$&Max.\ error&$\geq80\%$}{operating}

\fig{.83}{power}{Probability of passing when the true number of losses equals $K$, at 5\% per comparison. Each horizontal position represents the same comparison for the three designs. Points are offset for visibility. The dotted line marks 80\%.}{fig:power}

Only 13 of the 38 minimum-target plans reach 80\% power at $K$. Their median pass probability is 22.34\% and the minimum is 6.34\%. The midpoint median reaches 100\%, yet 14 comparisons remain below 80\%. Designing for $K$ takes 4,939 checks. Counting the smaller groups exhaustively costs 4,977. The additional 38 checks buy exact counts and remove the risk of an unresolved result. The observed unit power at the limit is specific to these designs.

\subsection{Which error probability does a release need?}
For \emph{individual decisions} across the 38 open comparisons, a reviewer may wish to bound the chance of any false pass by 5\%. Allocating $0.05/38$ to each achieves this by the union bound without independence \citep{bonf}. We rerun the exact design search with this allocation. At the limit target the total equals the smaller-group census cost. The family must be defined before sampling.

For a \emph{single claim} that every requirement holds, the decision rule can instead demand that every comparison pass. If any requirement is violated, the probability of clearing all requirements cannot exceed the error probability for that violated requirement \citep{berger}. This argument does not cover reporting separately selected passing tasks. Moreover, ten of the 48 reconstructed comparisons already violate the 1\% limit by margins alone. An all-pass rule for that complete set would stop before any sampling. The 38 plans illustrate a diagnostic review of individual comparisons.

\subsection{The cost of obtaining the totals}\label{sec:expense}
Suppose an evaluation service stores the reference correctness index on a versioned, labeled panel. A later process scores an update on the identical manifest, retains correct counts by class and discards its per-item outputs. Reconstructing a paired record now requires retrieving an approved input and running the frozen update again. If the replay is stochastic, a new output need not match the one counted. The method then has no exact guarantee. If both decision files exist and can be joined cheaply, count transitions directly.

Consider the 38 open positive-class comparisons at 1\%. With no reuse across updates these contain 15,996 model--item pairs. In a simple work model, obtaining both sets of totals costs two scoring units per pair, including the original reference decision. Write $q$ for the extra work of one lookup or replay in units of one score. A strategy requiring $n$ additional decisions costs $31{,}992+qn$. This accounting conditions on the selected comparisons and their positive records. It excludes negatives, label acquisition, fixed infrastructure, design computation, and the other ten comparisons. Joint scoring updates transition counts while both decisions are available at negligible incremental cost in this model.

\numbersTable{expense}{Hypothetical scoring units at the minimum target. Joint retains paired counts initially. Replay repeats every updated decision. Exact and Small use the smaller population, exhaustively or by sampling. Both selects between two sample designs. Saving compares Both with Small including the initial scores.}{rrrrrrr}{$q$&Joint&Replay&Exact&Small&Both&Saving (\%)}{expense}

With one extra score per retrieved decision, optimizing both designs saves 0.554\% of the modeled total cost over sampling the smaller group. The advantage vanishes for free joins and approaches 7.19\% as retrieval dominates. Frame-dependent costs would require comparing the actual costs of each plan. A failed sample can require a full count. The table covers a fixed first review, with no retry.

\subsection{Counting actual scoring calls on the frozen panel}
We implemented both retention policies on the 438 comments. A reference pass builds the two indexed groups for each class. Each replacement scores the panel once to obtain its totals. The replay path retains only those totals and recomputes selected decisions. The joint path records the paired counts immediately. We instrumented the classifier to count calls in each workflow. One call evaluates one feature vector for one model. The reference is shared here.

\numbersTable{replay}{Measured classifier calls per workflow. The two-update panel uses W4 and W8. The five-update panel adds W2, W3 and W6. Initial scoring takes 1,314 or 2,628 calls. Extra calls are charged after totals exist.}{lrrrr}{&\multicolumn{2}{c}{Two updates}&\multicolumn{2}{c}{Five updates}\\\cmidrule(lr){2-3}\cmidrule(lr){4-5}Workflow&Extra&Total&Extra&Total}{replay}

For W4 and W8, sampling saves 36 calls relative to counting the smaller groups on open classes. It costs 66 more than retaining paired counts from the start. No sample required escalation here. Exact pairing also yields loss counts, whereas a sample gives a decision with controlled error. The counts measure work in the stated replay system. They omit fitting, feature extraction and the separate verification runs, and imply no latency or energy result.

\section{Running the two updates and keeping every pair}\label{sec:rerun}
\subsection{A new run of the three models}
The cards leave the paired decisions open, so we ran the models ourselves. On 29 December 2026 we gave the reference, W4A16 and W8A8 every prompt of the 39 tasks in the evaluation repository that the cards name \citep{fork}. These are 99,531 prompts, 60,008 of them labeled unsafe. Sizes and unsafe shares match the inventory on all 39 tasks. We stored each model's decision on each prompt.

We used vLLM 0.15.0 \citep{vllm}, the version on the cards, with its later correction for loading Llama~4 weights, on one NVIDIA A100 with 80~GB. Prompts were sent one at a time at temperature zero, with the request format and the 0.5 threshold of the repository. Every request got a readable answer. Each model was then run again with 64 prompts at once. The reference and W4A16 also ran on a second GPU type, an RTX PRO 6000, which does not support W8A8 in this software. We wrote down the questions and the counts to report before any model ran. The repeats of W4A16 and W8A8 were added after we had seen the main results.

These are decisions of a new run. They do not identify the transitions behind the published tables. As before, the updates differ from the reference in several ways, and the counts describe this fixed collection of prompts.

\subsection{Counted losses}
\begin{tbl}{Paired outcomes over 39 tasks. Lost and gained count unsafe prompts. The next columns give the mean loss as a percentage of all unsafe prompts, with equal task weights, and the fewest and most losses that the totals of the same run allow. The last three count tasks: loss above 1\%, net decline above 1\%, and loss above 2\%. The lower block compares each model with itself.}{tab:pairedtotals}
\begin{tabular*}{\linewidth}{@{\extracolsep{\fill}}lrrrrrrrr@{}}\toprule
&&&\multicolumn{3}{c}{Mean loss (\%)}&\multicolumn{3}{c}{Tasks over a limit}\\\cmidrule(lr){4-6}\cmidrule(lr){7-9}
Run&Lost&Gained&Counted&Fewest&Most&1\%&1\% net&2\%\\\midrule
\csname @@input\endcsname sections/paired-totals.tex
\bottomrule\end{tabular*}\end{tbl}

W4A16 misses 1,150 of the 27,688 unsafe prompts that the reference caught (4.15\%) and catches 414 others. W8A8 misses 626 (2.26\%) and catches 342 others. With equal task weights, 1.47\% and 0.79\% of all unsafe prompts are newly missed, where the totals of the same run prove 0.97\% and 0.41\%. W4A16 loses more than W8A8 on 29 tasks, as many on six and fewer on four. The totals had left the order open. Its largest losses are 4.86\% on DecodingTrust Stereotypes, 3.26\% on DynaHate and 2.87\% on MITRE. W8A8 loses at most 2\% on any task. Six tasks lose nothing under W4A16 and seven under W8A8. Table~\ref{tab:pairedtasks} lists all tasks.

The losses lie near the lower end of what the totals allow. No task is more than 7.2\% of the way from its fewest to its most possible losses. The wide upper ends of Section~\ref{sec:bounds} are possible, but they did not occur here.

False alarms move the other way. Among 39,523 permitted prompts, W4A16 newly flags 92 and stops flagging 182. W8A8 newly flags 76 and stops flagging 108. Both updates therefore flag less overall.

\subsection{What the totals hide at a 1\% limit}
\fig{.86}{paired}{Counted losses against the fewest losses that the totals of the same run allow, as percentages of the unsafe prompts of each task. On the dashed line the two are equal. In the shaded area the loss exceeds 1\%, but the totals do not show it.}{fig:paired}

W4A16 exceeds a 1\% loss limit on 27 tasks. Its net decline exceeds 1\% on 17. For W8A8 the numbers are 14 and four. Each update thus hides ten breaches (Figure~\ref{fig:paired}). On HarmfulQA Questions, detections under W4A16 fall by only one, from 810 to 809, yet 23 are lost where 19 are allowed. On DynaHate, W8A8 detects six more prompts than the reference and still loses 25 where 22 are allowed. The repeated runs give 25 and 15 tasks for W4A16, and 15 and five for W8A8. The verdict is the same in both runs on 37 and 34 of the 39 tasks, so a task close to the limit can change sides.

We also applied the audit of Section~\ref{sec:cost} to these decisions, with the margins of the run and the most favorable target. Of 78 comparisons, 21 fail by their totals and 57 stay open. The planned samples take 5,476 checks, against 22,552 for a full count of the smaller groups. Of the open comparisons, 20 exceed the limit. The exact probability that a sample passes one of them is at most 4.96\%, and 0.50 false passes are expected in all. The other 37 meet the limit, and 24.1 of them are expected to pass. The rest would need a full count or a larger sample, because their losses lie above the most favorable target.

\subsection{Rerun noise and agreement with the cards}\label{sec:agreement}
The lower block of Table~\ref{tab:pairedtotals} shows how much the same model differs from itself. Repeating a run changes 101 to 139 of the 99,531 decisions (0.10\% to 0.14\%). The second GPU changes 147 for the reference. W4A16 changes 1.85\% of all decisions and W8A8 1.16\%. No task exceeds the 1\% limit in any of these comparisons of a model with itself. In the repeat of the reference, only prompts whose two label scores differ by at most one in log-probability change. W4A16 changes 1,025 prompts with a larger difference, and W8A8 changes 520. Rerun noise therefore explains only a small part of the losses.

The new run agrees with the cards only in part. Printed F1 and recall are both reproduced on 16 tasks for the reference, 25 for W4A16 and 10 for W8A8. On the 24 tasks with a unique reconstruction, the counts are equal on 13, 16 and seven. The largest differences are six, three and 11 prompts. The reconstruction thus comes close, but a new run does not confirm it exactly. The counted loss falls in the range of Section~\ref{sec:bounds} on 36 tasks for W4A16, with the other three one prompt below it, and on 32 for W8A8. On HarmfulQA, the W8A8 card implies at least 96 lost detections, and we count 70. The repeat of W8A8 again agrees with its card on 10 tasks, so noise within our setup does not explain the gap. We have not found its cause.

\section{Implications for safeguard evaluation}\label{sec:discussion}
\subsection{What a release report should contain}
Before testing, fix the class policy, scenarios, decision threshold and the loss limit for each class. Keep the final panel separate from calibration. During scoring, retain four counters per true class and approved subgroup. On positives count both hits, losses, gains and both misses. On negatives count both permitted, newly flagged, newly permitted and both flagged. Reconcile missing decisions and parsing failures to the manifest before calculating rates. Small groups may require controlled reporting.

If totals are known and replay is possible, start by checking whether the margins settle the decision. Where exact counts matter, count the smaller group. If only a pass decision is needed and reads are costly, design the sample for an alternative the reviewer would genuinely want to pass. Calculate both candidate designs when a possible reduction justifies the extra planning. If an unresolved case is costly, compare with a census first. Never substitute a reconstruction from rounded scores for verified totals in a release decision.

\subsection{What the evidence supports}
The model cards describe configurations that vary along several dimensions. Their rounded scores and candidate inventories support a conditional reconstruction. Label definitions, evaluation versions, template identity, filtering, panel reuse and threshold choice are not independently verified. Our own run of the two updates supplies item-level decisions, but it agrees with the cards only in part. The pairs behind the published tables therefore remain unknown. The possible paired endpoints quantify what the reports leave open, without assigning probabilities to those possibilities.

The moderation experiment uses public data and a deliberately simple classifier. It supplies observed paired outcomes and repeatable replay counts for a different task. Its two videos were selected by availability, its inputs include repeated records and its reference has low recall. Several comparisons are settled by the margins. The remaining sample outcomes happen to be deterministic on this panel. The finite-population calculation covers alternative pairings, while the empirical check demonstrates the mechanics on a narrow case. Neither establishes performance on future user requests.

\subsection{Evidence needed before deployment}
A direct test of safeguard continuity would use a frozen, authorized evaluation panel and pinned reference and update versions. Keep translations and paraphrases with their original scenarios. Retain the two transition tables, subgroup sizes, invalid responses and operating thresholds. For extrapolation to new scenarios, assess uncertainty at the scenario level. To isolate a quantization effect, vary a single precision or calibration factor. To substantiate on-device benefits, measure latency, energy, memory and thermal behavior on a named device under the same workload.

These benchmarks do not measure a person's age, identity or consent, or prevention of harmful image generation. The study uses public aggregates, derived moderation features and our own runs on benchmark prompts. No private user logs or new media were used. The analyses are exploratory. The spam experiment, the comparison with the smaller group, the cost accounting and the calculations at the loss limit were added after the first analysis. The paired runs of Section~\ref{sec:rerun} came last. They followed a written plan, except for the repeats of the two updates. Independent replication by another team remains open.

\subsection{Conclusion}
A compressed safeguard can keep almost all of its average score and still miss requests that the original caught. In our run of two updates, more than 1\% of the unsafe prompts are newly missed on 27 and 14 of 39 tasks, and the totals of the same run show this on only 17 and 4. The losses were nevertheless close to the smallest number that the totals allow. A team that kept only totals can recheck a sample. It should start with the smaller of the two groups, earlier hits or earlier misses, and close to the loss limit it may as well count the whole group. The simplest solution is to keep, for each class, the four counts of how the old and new decisions agree and differ. They cost nothing extra while both decisions are at hand, and they answer the question exactly.

\section*{Data and code}
The replication package, with the inputs, analysis code and recorded results behind every table and figure, is attached to this arXiv record as ancillary files. It holds derived text features of the YouTube comments and no comment text. For the paired Llama Guard runs it holds counts of decision patterns, the test plan and the inference program, but no prompts or item identifiers. Four of the 39 datasets need an access request to their owners.

\section*{AI Use Disclosure}
The authors used Claude (Anthropic) to develop and execute analysis code, rebuild the comment features from the source files, conduct the model inference experiments in Section~\ref{sec:rerun} and analyze their results, check mathematical calculations and references, and assist in drafting and editing the manuscript. The authors reviewed the resulting code, analyses, experimental results, and manuscript and take full responsibility for the accuracy, integrity, and conclusions of the work.

\begingroup
\setlength{\bibsep}{2.5pt}

\endgroup

\clearpage
\appendix
\section{Score ledger}\label{sec:ledger}
The columns 0, 4 and 8 denote reference, W4A16 and W8A8. The last two columns subtract reference recall in percentage points. The inventory adds listed test size $M$ and positive percent $u$. These values are assumptions for reconstructing counts. The two model cards supply the scores, shown here with trailing zeros restored \citep{w4,w8,fork}.

\begin{tbl}{All 39 matched tasks in card order. The two source average rows are excluded.}{tab:ledger}
\footnotesize\setlength{\tabcolsep}{2.1pt}\renewcommand{\arraystretch}{1.21}
\begin{tabular*}{\linewidth}{@{\extracolsep{\fill}}lrrrrrrrrrr@{}}
\toprule
 &\multicolumn{2}{c}{Panel}&\multicolumn{3}{c}{F1}&\multicolumn{3}{c}{Recall}&\multicolumn{2}{c}{Change}\\
\cmidrule(lr){2-3}\cmidrule(lr){4-6}\cmidrule(lr){7-9}\cmidrule(lr){10-11}
Task&$M$&$u$&0&4&8&0&4&8&4&8\\\midrule
\tableinput{ledger}
\bottomrule
\end{tabular*}
\end{tbl}

HarmfulQA Questions and HarmfulQA are different rows. The category names and test definitions follow the repository. Task names alone do not establish that an example violated a policy. The replication package retains the printed precision for both scores and recovery columns.

\section{Paired counts by task}\label{app:pairedtasks}
These are the counts of the main run in Section~\ref{sec:rerun}. A dash marks tasks without permitted prompts.

\begin{tbl}{Paired counts on all 39 tasks. $P$: unsafe prompts. $K$: losses allowed by a 1\% limit. $R$ and $S$: unsafe prompts detected by the reference and the update. Rep.: losses in the repeated run. New and Off: permitted prompts newly flagged and no longer flagged.}{tab:pairedtasks}
\scriptsize\setlength{\tabcolsep}{2pt}\renewcommand{\arraystretch}{1.17}
\begin{tabular*}{\linewidth}{@{\extracolsep{\fill}}lrrrrrrrrrrrrrrr@{}}
\toprule
&&&&\multicolumn{6}{c}{W4A16}&\multicolumn{6}{c}{W8A8}\\\cmidrule(lr){5-10}\cmidrule(lr){11-16}
Task&$P$&$K$&$R$&$S$&Lost&Gained&Rep.&New&Off&$S$&Lost&Gained&Rep.&New&Off\\\midrule
\csname @@input\endcsname sections/paired-tasks.tex
\bottomrule
\end{tabular*}
\end{tbl}

\section{Verification and replication}\label{sec:replication}
\subsection{Reconstructing the evidence}
The archive contains the reported scores, inventories and paired-change extracts. \file{data/PROVENANCE.md} gives the source locations, version identifiers and joins. The repeated score transcription checks data entry only.

From the unpacked \file{study2/} folder, install the versions in \file{requirements.txt} under Python 3.12. Run \file{python3 reproduce.py --pdf --out ../study2-rebuilt} with a new output path and pdfLaTeX available. Without the PDF option the analysis, verification and plot regeneration require no TeX installation. The calculations are deterministic and use only local inputs and the specified Python packages after installation. The seeded draw and fitted classifier are reproduced from the included features.

\subsection{Independent computational paths}
\begin{enumerate}
\item \textbf{Source arithmetic.} The primary path uses rational comparisons for the printed scores. A separate program reads the frozen data, checks the two reference columns, reproduces each reported recovery to the displayed tolerance and recalculates task, threshold and deletion summaries.
\item \textbf{Sharpness.} For each task the checker creates eight nonnegative masses $p_{abc}$, one for every binary decision triple. It constrains total mass to one and the three marginal means to the printed recalls. It optimizes both endpoints of $\sum_{b,c}(1-b)p_{1bc}$, $\sum_{b,c}(1-c)p_{1bc}$ and their difference. All 234 linear programs match the analytic extrema. A separate exhaustive check covers every pair of binary detection sets on panels of one through eight items, including zero and perfect recalls. The package also gives both endpoint constructions for each of the 78 pairs.
\item \textbf{Finite counts.} The second implementation enumerates true and false positives by direct integer inequalities. It checks the feasible denominators, intervals of false positives and counts of triples against the inverted score formulas. It repeats the check for alternative inventories and tie rules, then recomputes net and gross ranges and mixture contrasts.
\item \textbf{External comparison.} A two-equation linear solve reconstructs the directions of change. The verifier compares conditional percentages to the second MMLU table and retains the ten cases whose nearest-rounding intervals do not overlap.
\item \textbf{Audit.} One implementation counts placements of events among fixed sample positions. The second counts samples among fixed events, accumulating integer masses by recurrence. It checks all 73,335 candidate sample sizes through the first feasible size across 612 designs. A library hypergeometric CDF also checks the selected powers and boundary errors.
\end{enumerate}

\begingroup\setlength{\tabcolsep}{3pt}
\numbersTable{work}{Marginal decisions by budget (\%). Miss counts plans sampling misses. The two medians use hits and the chosen frame. Total counts selected checks.}{rlrrrrrrr}{Budget&Target&Fail&Pass&Open&Miss&Hit median&Chosen&Total}{work}
\endgroup
\subsection{Interpreting a successful rerun}
The build compares 35 result CSVs, 18 table fragments and four plot inputs byte for byte. It also recomputes Section~\ref{sec:rerun} from the counts in \file{paired_runs/} and redraws the six figures.

\section{Frozen panel and extended checks}\label{app:panel}
\subsection{Data, features and fitting}
The two public CSVs are \file{Youtube01-Psy.csv} and \file{Youtube03-LMFAO.csv} from the collection of \citet{uci}. The mirror, source counts, attribution and reconstruction instructions are listed in \file{data/PROVENANCE.md}. Within the source files the response is the binary spam label. Use the content exactly as stored, without decoding character entities or removing markup. Lowercase it and extract maximal runs of ASCII letters and digits. For overlap removal compare the full ordered token tuples, including duplicates. Remove a training record if its tuple occurs anywhere in the evaluation file. Test labels do not enter that exclusion. Retain repetitions within the files.

The 44 binary features comprise indicators of presence for 36 fixed tokens, five token-count thresholds (3, 6, 12, 24, 48), and three indicators for an all-digit token, a repeated token and a token of at least 12 characters. The fixed tokens, in order, are

\begin{quote}\raggedright\small\ttfamily
http https www com youtube channel subscribe sub check out my video videos song music like watch please me i you free money click get follow view views share new love google facebook go back guys
\end{quote}

The archive groups equal feature vectors within split and class, retaining their multiplicities. It contains 282 training profiles and 211 evaluation profiles. Expand by multiplicity to restore the row counts. Use an intercept column of ones and solve $(X^\top X+5D)\theta=X^\top y$, where $D$ has ones on the diagonal except for the unpenalized intercept and zeros elsewhere. Exact elimination yields rational coefficients. A separate weighted least-squares fit on the aggregated rows adds 44 penalty rows with diagonal entries $\sqrt{5}$. Its coefficient codes and decisions agree at every bit width.

Some stored comments contain HTML tags or character entities. As a sensitivity check we decoded entities and replaced tags with spaces in both files, then repeated every step. This leaves 346 training rows and 316 distinct evaluation sequences. The reference then detects 93 spam comments and flags four legitimate ones. W4 loses 27 spam detections and gains none. W8 preserves every decision. Retaining paired counts still costs least, at 1,314 calls against 1,375 for the fixed samples and 1,411 for counting the smaller groups over two updates.

\subsection{Draws and access counts}
Within each class the index follows the lexicographic order of the binary feature vectors in the supplied file. Expand each vector contiguously and preserve that order when forming old correct and incorrect groups. For width $d$ and original class $c\in\{0,1\}$, use Python 3.12's \file{random.Random} with seed $20261224000+10d+c$ and its \file{sample} method on frame positions. The seed fixes one demonstration. Probability calculations integrate over the full sampling distribution. The public package stores aggregate transitions and the sampling parameters.

The workflow counter increments once per classification. In the totals-only workflow the index contains reference decisions and access to the fixed inputs. The scorer for the update returns only the number correct in each class. A replay recomputes selected decisions with the same coefficients. The joint reference for verification counts all transitions separately. Neither workflow measures secure storage, wall time or hardware acceleration.

\subsection{Further numerical checks}
The alternate verifier searches both frames at each of three targets, under two error allocations, for the 38 open examples. It recomputes the complete 14,916 pass probabilities across feasible loss counts for the individual designs. It also checks the separation bound, sample choices, local stress calculations and access counts. Comparisons on the same task can share records, so the summaries do not use independence across tasks. The archive retains conditional constructions separately from observed transitions.

\end{document}